# Towards a Broad View on Meaningful Data Context for Agentic AI

Ralph Foorthuis [a]
*HEINEKEN International*
*ralph.foorthuis@heineken.com*

Keywords: Context Management, AI agents, Large Language Models, Semantics, Metadata, Context Layer, Context Engineering, Datasets, Data Context.

Abstract: Large Language Models have introduced powerful capabilities for developing AI agents that are able to reason and operate autonomously. However, they also come with non-deterministic, unpredictable and hallucinatory behavior and do not have knowledge of the specific data sources or of other characteristics of the organizational setting. This study introduces a broad perspective on meaningful data-related context that grounds AI agents in the setting they operate in. The theoretical view features three levels of data context, namely 1) raw data, 2) metadata and prepped data, and 3) contextualized data. In addition, three context management patterns are introduced, i.e. the top-down, bottom-up and self-managed patterns.

## 1 INTRODUCTION

Large Language Models (LLMs) and Generative AI (GenAI) in general have introduced powerful capabilities for developing AI agents that are able to reason and operate autonomously (Mei et al. 2025, Atil et al. 2025, Yu et al. 2026, Mohsenimofidi et al. 2026). However, this technology also brings with it non-deterministic, unpredictable and hallucinatory behavior, as well as a strong sensitivity to the used prompts (Suri et al. 2023, Gao et al. 2024, MacMaster & Sinistore 2024, Mei et al. 2025, Atil et al. 2025, Song et al. 2025, Han et al. 2026). Moreover, the base models are stateless and trained on generic information. They therefore lack the knowledge of the specific situation, such as the given organizational setting and its intricate data sources, and struggle with the resulting ambiguity and complexity (Suri et al. 2023, Mei et al. 2025, Patel et al. 2026, Shen et al. 2026, Kim et al. 2026, Long & Ferguson 2026, Rumiantsau & Fokeev 2026). It is therefore crucial that AI agents are grounded in the setting they operate in by providing them not only with the required data but also with semantics and other relevant context. This informs the agent about, for example, the meaning of the data elements, relationships between columns, which datasets should be considered the source of truth, appropriate data usage, and how certain metrics need to be calculated. The availability of this contextual knowledge should improve data retrieval and reasoning, decrease hallucinations and token costs, and facilitate actions and decisions that are effective, explainable, traceable and trustworthy.

The era of AI agents is still in its infancy. It is highly likely that many new and wildly diverse agentic use cases will surface in the coming years, resulting in the need for more high-quality context in various forms. Moreover, we currently do not have definitive knowledge about what the best types of context are for what sorts of use cases. At the same time most research studies focus on a limited number of contextual elements (see next section). This study therefore puts forward a broad definition of meaningful context for the data that are used by (semi)autonomous Artificial Intelligence (AI) implementations. This context is described here from the perspective of context management, not from the perspective of (engineers who implement) LLM agents. The definition is “broad” because of several reasons. First, it covers a wide variety of techniques and assets that provide meaning and other context, including structured metadata, data models, knowledge graphs, natural language instructions, annotations and others. Second, it includes agent-specific data context as well as generic data context that is relevant for multiple agents. Finally, the presented ways for managing data context include both individual, local activities (bottom-up) and governed centralized initiatives (top-down).

[a] https://orcid.org/0000-0003-1132-4767

The contributions of this study are threefold. First, a broad definition of data context for agentic AI. Second, a framework featuring multiple levels of data context. Finally, three context management patterns and their interrelationships.

This paper proceeds as follows. Section 2 defines basic terms and discusses related work. Section 3 introduces the perspective on data context for AI, including the levels and patterns. Section 4 is for discussion and section 5 presents the conclusions.

# 2 TERMS AND RELATED WORK

## 2.1 Definitions

This section defines several key terms. An *AI agent* is an IT implementation of a (semi)autonomous actor that pursues goals, is capable of reasoning and adapting, and demonstrates a certain degree of independent decision making (Mohsenimofidi et al. 2026, Yu et al. 2026, Long et al. 2025, Suri et al. 2023). In this study it consists of an LLM or similar model – which performs at least some of the reasoning – and the agent-specific memory, code, skills and tools. These agents range from conversational AI that reasons over data for question answering to highly autonomous implementations that execute tasks and make decisions with minimal to no human involvement.

In the broadest sense *context* refers to everything that the agent needs for the task, including external tools, (meta)data and human input (Huang et al. 2026, Mei et al. 2025, Schmid 2025). *Data context* is a subset of this and refers to the data that the agent needs plus everything required to make these data meaningful and practically usable. In this study the agent’s (non-parametric) memory is also discussed as part of the data context because it sits outside the LLM and therefore plays a role in informing and harnessing the model. The next sections are dedicated to defining the concept of data context in more detail.

*Data* are statements and fact representations about the world (c.f. DAMA 2017). This covers structured data as well as un/semi-structured data such as documents, video, audio and other types (ibid., Mazumdar et al. 2019, Foorthuis 2021).

An *enterprise* refers to an organization, a domain or division within an organization, or even a network of organizations (Lankhorst 2009, The Open Group 2011, Foorthuis 2012). Data context can reside at the enterprise level, meaning it is *generic* context that is relevant for multiple AI agents. Conversely, context may also be *specific* and local, and thus applicable only for an individual AI agent.

## 2.2 Related Work

Context for artificial intelligence is not a new topic and was in the 1990s already deemed highly relevant for knowledge-based AI systems (Brézillon 1999). The acknowledgment of context for data is also not new and acknowledged previously for e.g. linked open data (Feilmayr & Wöß 2016). More in general the importance of metadata has long been recognized (e.g. Begg and Connolly 1998, Greenberg 2005, DAMA 2017). However, context for non-deterministic LLM-based agents became popular in the 2020s due to their high potential for software engineering, (semi)autonomous AI agents, and data querying via natural language (e.g. Lewis et al. 2020, Suri et al. 2023, Allemang & Sequeda 2024, Avila et al. 2024, Shkapenyuk et al. 2025, Shen et al. 2026).

The rapidly growing body of context-related research includes studies on semantic layers (Rumiantsau & Fokeev 2026, Kim et al. 2026), ontologies and knowledge graphs (Allemang & Sequeda 2024, Avila et al. 2024), natural language context (Mohsenimofidi et al. 2026) and retrieval-augmented generation (Gao et al. 2024, Shan 2024). However, these typically focus on only a few context elements. Other publications take a broader view. Bhutani (2026) defines a ‘verifiable context layer’ for AI, but differs from the current study with its strong focus on (legal) governance and IT vendor offerings, exclusion of several context elements, and limited academic theory. Döhmen et al. (2026) also take a wider view but focus on structured data sources and do not discuss e.g. ontologies and knowledge graphs.

The current study thus presents an inductively developed and very broad view on data context by taking into account both the academic literature and practitioner publications, and leveraging both classical and new insights (including from preprints).

# 3 DATA CONTEXT FOR AI

This section presents a broad view on data context for (semi)autonomous AI. Section 3.1 introduces three generic levels of context, namely *raw data*, *metadata and prepped data*, and *contextualized data*. Section 3.2 subsequently applies these levels to three context management patterns, namely the *top-down*, *bottom-up* and *self-managed* patterns.

## 3.1 Levels of Data Context

This section presents three levels of contextual resources that jointly make up a broad conceptual data context layer. Figure 1 presents the summary.

### 3.1.1 Raw Data

These are the data sources that hold the facts about the world that the AI agent needs to know for task handling and that are usually difficult to understand and correctly process without sufficient background knowledge. The sources therefore need to be enriched with meaning and additional context to be interpreted and reasoned over correctly. Raw data can take various forms (Tan et al. 2014, Mazumdar et al. 2019, Foorthuis 2021, Koukaras & Tjortjis 2025):

- *Databases* and other types of managed *data stores* that hold a wide variety of data structures, such as relational data, sequence data, graphs and geographical information.
- *Individual files and messages* with structured data (e.g. CSV, JSON, XML, Parquet, Protobuf) or un/semi-structured data such as text documents, images, audio and video (e.g. PDF, JPEG, MP3, MP4). Such data can be located on a file storage or may be received via online integrations, such as API calls or incoming event messages.

Many of these raw sources hold data that are relevant for a multitude of stakeholders and use cases, and therefore need to be available and described in a generic and reusable way.

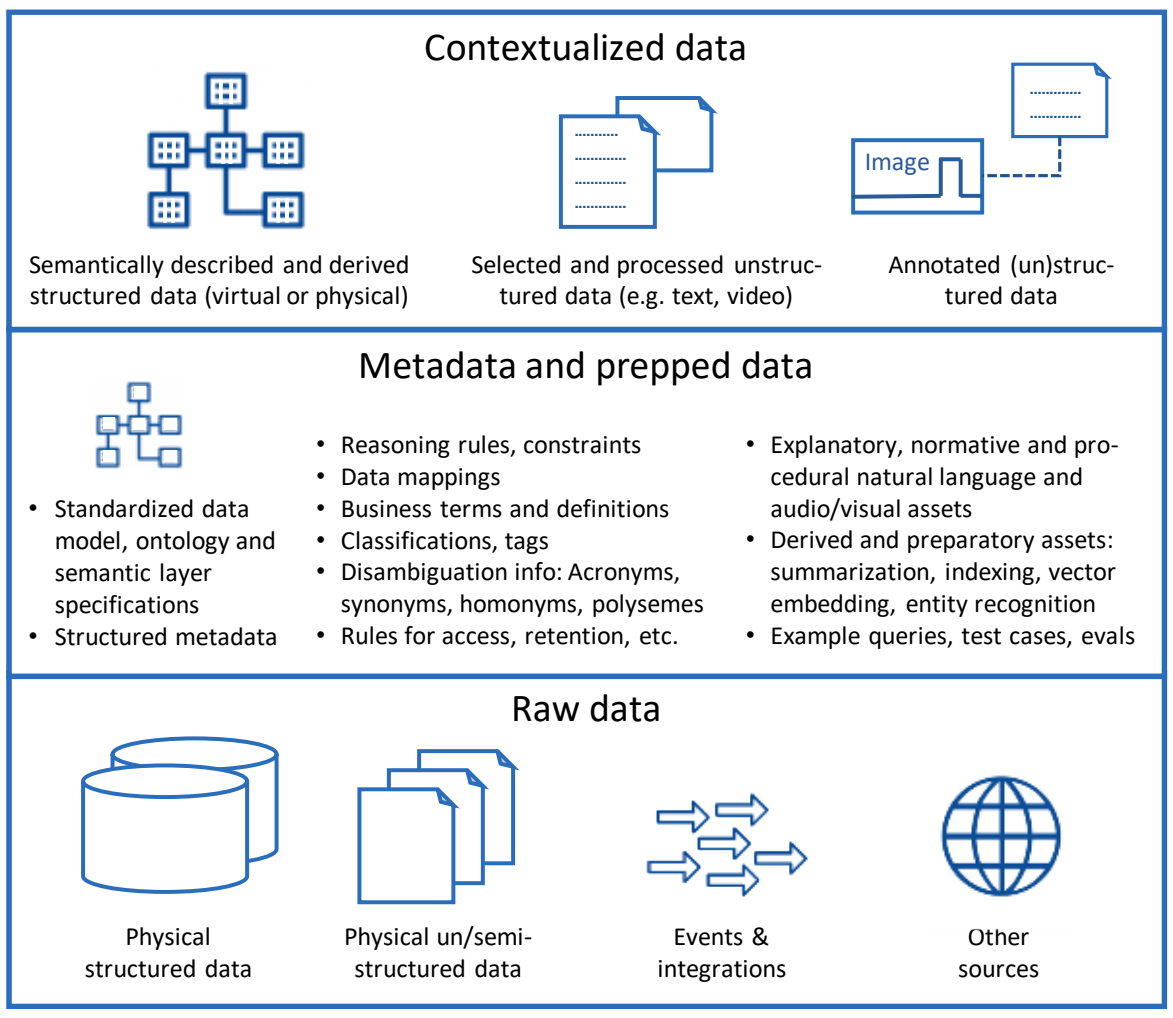

Figure 1: Three levels of data context

### 3.1.2 Metadata and Prepped Data

This consists of the meaningful description and explanation of the raw data sources to facilitate their correct interpretation and usage. This context has traditionally been important for humans, such as users, IT engineers and (self-service) data analysts, although these actors may already be partly equipped with this as tacit or explicit knowledge, or have an assisting colleague (c.f. Nonaka 1994). For an automated AI system it is even more crucial to be explicitly provided with this knowledge. For example, many datasets have physical schemas that are not immediately interpretable because of the technical, abbreviated or outdated names used for the tables and columns. These therefore need to be mapped to meaningful business names and their definitions, as well as to all kinds of classifications, instructions, quality indicators and many other enriching elements. The preparation of the raw data by e.g. summarizing and indexing them, so that they can be meaningfully used at a later stage, is also an important task here. The next sections will discuss all of this in more detail because it is especially this level that requires additional effort to ensure that AI can understand and use data correctly.

Metadata and prepped data can be expressed in various forms:

- *Data model specifications* such as conceptual, logical and physical data models as well as UML class models. These include entities and attributes with meaningful names and clear definitions, as well as data types, relationships, cardinality and keys (Begg & Connolly 1998, DAMA 2017, Foorthuis 2026).
- *Ontology models* that are created in RDFS, OWL, CLIF and other formats. An ontology is a formal specification of a shared worldview that comes with rich semantics and inference rules, and often takes the form of a graph (Klein 2001, Sowa 2008, Allemang & Sequeda 2024, Feilmayr & Wöß 2016, Brézillon 1999).
- *Semantic layer specifications* that offer the curated, reusable, business-oriented definition of data elements used for reporting and business intelligence such as measures, facts, dimensions, calculations, question-dependent joins and other elements (Rumiantsau & Fokeev 2026, Kim et al. 2026). This may be stored in proprietary structures or open formats such as the YAML-based OSSIE/OSI standard (Apache 2026).
- *Structured metadata* that explicitly represent business terms and their definitions, classifications, value domains, version information, schema tags, field mappings, quality expectations, et cetera (Greenberg 2005, DAMA 2017, Shkapenyuk et al. 2025, Abedjan et al. 2018, Ye 2026). These metadata are typically stored in catalogs, databases or formats such as YAML, JSON, XML and CSV. An example is the YAML-based Open Data Contract Standard (Bitol 2025).

- *Unstructured explanatory and instructional artifacts* that describe the data, schemas, join paths, legal and responsible usage norms, disambiguation information, and organizational settings in the form of natural language or in visual and audio formats. Examples of such artifacts are PDF and office documents, (Markdown) text files and visual models (cf. Mohsenimofidi et al. 2026, Rumiantsau & Fokeev 2026, Ye 2026).
- Various *derived and preparatory information artifacts*, such as summaries, indexes, latent embeddings in a vector database, as well as example queries and test cases for the evaluation of agents (Lewis et al. 2020, Gao et al. 2024, Shan 2024, Sankar 2025, Döhmen et al. 2026, Karpathy 2026).

### 3.1.3 Contextualized Data

These are the substantive datasets and data instances made available to an AI agent in a meaningful and practically usable way, so that they can be interpreted and leveraged correctly and be subjected to meaningful reasoning. Creating and offering contextualized data requires leveraging the raw and prepped data as well as the metadata from the other levels. Contextualized data can take various forms:

- *Virtual views* on top of the actual physical data that translate incomprehensible, technical or outdated table and column names to meaningful names, for example using SQL views or data virtualization (Rockoff 2011, DAMA 2017, Döhmen et al. 2026). Alternatively, these derived and meaningful data may be *persisted* in the form of materialized tables or as e.g. JSON, XML, ARFF or Parquet files that allow inclusion of metadata.
- Implemented *semantic layers* that provide access to data and business intelligence insights by means of dimensions, facts, measures, calculated metrics and KPIs (Kim et al. 2026, Rumiantsau & Fokeev 2026).
- *Knowledge graphs* that populate ontology models with data instances and offer reasoning capabilities to derive new information (Allemang & Sequeda 2024, Avila et al. 2024, Ehrlinger & Wöß 2016). For example using RDF, OWL or proprietary technologies that offer data in graph formats.
- *Selected and annotated images, videos, audio and other (un)structured data* at various levels of granularity (e.g. small snippets or entire files). The annotations convey meaning and can range from simple tags to elaborate model-based support (Kipp & Campbell 2010, Hollink et al. 2005).

Agents may have access to any of the three contextual levels. In some cases the contextualized data are well-managed and sufficient for the task, while in other cases the agent needs to leverage the metadata to create a query in order to retrieve data from the raw source.

## 3.2 Context Management Patterns

This section describes and illustrates how the above mentioned levels of data assets manifest themselves in three different data context management patterns: top-down, bottom-up and self-managed. The latter essentially represents the memory that is specific to an individual AI agent, while the top-down and bottom-up patterns contribute to enterprise-wide context that can be used across multiple agents and use cases. Such enterprise-wide context is becoming increasingly crucial if agents are to operate with long interaction horizons in complex and dynamic real-world settings (Huang et al. 2026, Patel et al. 2026). Combining top-down and bottom-up dynamics has been shown to be valuable because these complement each other in terms of ambiguity, maturity and scope (Mom et al. 2007, Kim et al. 2014). Table 1 summarizes the patterns.

### 3.2.1 Top-Down Pattern

This pattern focuses on authoritatively managing the metadata, background knowledge and documentation of the raw data sources that are external to the individual data-consuming AI agent. This allows creating and offering high-quality contextualized data that an AI agent is able to understand and use. The top-down management ensures that all of this is consistent with or mapped to enterprise-wide terminology, models and other standards. This guarantees that the knowledge is in place to present a relevant (meta)data selection to the AI agent in a meaningful way, also allowing the data to be combined across sources. To ensure that this data context is of high quality and internally consistent it is delivered by an enterprise authority – e.g. a data owner, domain expert or central modeling team – or at least based on the authority’s managed and curated content. This authority also aligns, mediates and negotiates where needed. Top-down context is aimed at being highly reusable and trustworthy, but is unlikely to be complete since managing it involves a significant amount of dedicated work. It can therefore be expected that only the most important data sources are enriched with such strongly curated context, and even those may not yet be completed or made fully consistent. The left side of Fig. 2 illustrates the top-down pattern.

Table 1: Who manages context for whom and how?

| Pattern | Context manager (who manages?) | Context consumer (for whom?) | Approach (how?) |
|---|---|---|---|
| Top-down | Authoritative, mandated humans and AI agents | Multiple agents and humans (and their stakeholders) throughout the enterprise | • Focus on enterprise context and overall consistency and standardization<br>• Alignment, negotiation, validation<br>• Partially automated<br>• Taking the enterprise and broader industry into account |
| Bottom-up | Non-authoritative, distributed humans and AI agents | Multiple agents and humans (and their stakeholders) throughout the enterprise | • Focus on enterprise context, but from local/personal value and usage view<br>• Direct addition of fragments from a specific, individual perspective<br>• Significantly automated<br>• Taking specific use cases into account |
| Self-managed | The individual AI agent that uses the context (memory), and partly the human agent owners | The individual AI agent that manages and uses the context (memory), in order to serve that agent’s stakeholders | • Focus on context for a single agent<br>• Direct optimization of agent<br>• Almost fully automated<br>• Taking the use cases of the single agent into account |

In an organizational setting the *raw data sources* take the form of relevant business datasets, received events, and various un/semi-structured files. Prime examples are master datasets for vendors and products, as well as transactional events or sets with sales orders, purchase orders, inventories and financial postings. Such datasets are used for many crucial operational and analytical purposes.

In order to be interpreted and used correctly these raw resources need to come with sufficient meaning, procedures and norms in the form of *metadata*, such as mapping incomprehensible physical fields to meaningful business names with clear definitions. In the top-down pattern these names, definitions and mappings are not devised haphazardly, but are part of a well-managed, standardized and internally consistent enterprise-wide glossary and data model with clearly defined entities and attributes. A basic setup offers a mapping of the dataset’s physical tables and fields to the semantically clean and understandable standard model that can subsequently be offered as a virtual or materialized view (cf. Rockoff 2011, DAMA 2017). Research has shown that a clear data model already has significant benefits in text-to-SQL tasks (Döhmen et al. 2026). A more elaborate setup offers a rich ontology that not only uses such meaningful business names, but also specifies semantical relationships between entities, as well as inference rules that jointly provide a rich and understandable view on the data. The ontologies can subsequently be populated with data instances and offered in the form of a knowledge graph and queried via e.g. text-to-SPARQL (Allemang & Sequeda 2024, Avila et al. 2024, D’Abramo et al. 2025). Ontologies are a natural fit for a top-down setup because their goal is to represent a *shared* worldview and fulfill a central function (Brézillon 1999, Feilmayr & Wöß 2016, Ehrlinger & Wöß 2016). The same holds for an authoritative semantic layer specification of analytical metrics, facts and dimensions, with the focus then shifting more towards business intelligence and reporting use cases (Rumiantsau & Fokeev 2026, Kim et al. 2026). Data models, ontologies and semantic layers offer overlapping features but can complement each other when designed well. They also offer structures to automatically evaluate the quality of the data by means of schema validations (Foorthuis 2026).

Interestingly, instead of providing such domain knowledge (only) in the form of formally specified models, ontologies or semantic layers, with the advent of LLMs these semantics can also be captured in natural language, e.g. in Markdown text files. In the top-down pattern this typically amounts to the specification of (generic) agent skills. Studies have shown that such natural language context provides significant accuracy gains (Rumiantsau & Fokeev 2026, Döhmen et al. 2026). A benefit of this approach is that business experts rather than engineers can readily create and improve this context. In addition, it is fast and cost efficient because it does not require dedicated technologies. Natural language resources, such as explanatory documents, can also be offered to the AI agent as additional context. In fact, natural language context can be fed to AI agents in a wide variety of ways, namely in a descriptive, prescriptive, prohibitive, explanatory or conditional fashion (Mohsenimofidi et al. 2026) and can even be authored by AI agents themselves (Patel et al. 2026). Note, however, this will introduce more non-determinism and interpretation in the retrieval task compared to formal models and ontologies, in which mappings and rules are handled in a deterministic and predictable way (also see below).

In addition to the above the context can further be enriched by linking the datasets and their model elements to formal scoping and relevancy indicators, example queries, disambiguation information, policies and provenance information (cf. Sankar 2025, Patel et al. 2026, Döhmen et al. 2026, Feilmayr & Wöß 2016). Classifications and vocabularies can be used to index data and categorize them on e.g. content, sensitivity level and appropriate use cases, which at a later stage support searching, filtering and authorizing tasks. In the top-down pattern *controlled* lists and thesauri, thus managed by experts, are used for this (cf. Kipp & Campbell 2010).

The above provides a rich description of the data sources that the AI agent needs to use. Beyond this we can also describe the context of both the data and metadata. In an organizational setting this typically references the aspect areas acknowledged in architecture, which, in addition to *data*, are *business processes*, *IT applications* and *technology* (Lankhorst 2009, The Open Group 2011, Foorthuis 2012). This allows linking the data resources to the processes and IT applications that create and use them, as well as to *business goals* and *capabilities* (Lankhorst 2009, The Open Group 2019). Enterprise architecture tools and techniques allow modeling these aspects in a structured fashion, after which they can be included in the ontology or added as unstructured text to provide further context. It is known that these aspects provide relevant information, for example because knowledge of the given database technology is crucial to correctly generate a query in the specific SQL dialect (Shen et al. 2026).

The metadata described above can be created manually, but increasingly also in an automated way (see next section for more). However, a crucial characteristic of the top-down pattern is that, to ensure enterprise consistency and standardization, the context is validated and alignments, negotiations and mediations between actors take place (Timmermans & Epstein 2010, Ellingsen & Monteiro 2007). These are deeply social processes that require the authority to be neither a dictator nor a machine.

Combining the raw data and metadata allows for deriving *contextualized data* that can be readily understood by both AI agents and human users. Populating authoritative data models, semantic layers and ontologies with data instances can be relatively straightforward if the raw physical data is represented in a *structured format*, although this still requires domain knowledge, strict mappings and possibly complex transformation rules. However, it certainly becomes a non-trivial task when the source data are *unstructured*, as identifiers are usually absent and structured entities and relationships have to be derived from possibly fragmented text clues. Sophisticated rules, ML models or even LLMs then need to be used to populate the pre-defined semantic models (Yang & Mitchell 2016, Zhang et al. 2026).

The unstructured raw data can also be served as unstructured contextualized data. Although LLMs are, by nature, very capable of interpreting texts, additional context is still relevant. Metadata such as the topic, author and creation date provide indications of the relevancy and authority of the information, while the sensitivity class determines which users get access. Individual sections within a document or image may also be annotated to provide further enrichments. In the top-down pattern all these classifications are part of a managed enterprise standard, while subsequently classifying the individual documents is done by the author as part of a strongly managed federated setup.

The typical results of the top-down pattern can be explained more tangibly by discussing an example in an organizational setting. The bottom-left of Figure 2 shows a structured customer dataset “AccntP” that has a known physical schema, which is mapped to the authority’s meaningful and standardized business names of organizational entities and attributes, their definitions and business concepts, data model or ontology, rules, explanatory texts and sensitivity classification. For example, physical column “Rk” of table “AccntP” is mapped to the meaningful attribute “Rank” of the “Customer” entity, which is specified in the standard enterprise data model or ontology that is curated by the authority (e.g. the customer data owner or a central modeling team). Additional descriptive standards are also mapped, such as glossary terms, example queries and other background information. Moreover, all this data-specific knowledge can be linked to specifications of the organization’s business processes, IT applications and underlying technologies in which the data are created and used. With this information the dataset becomes richly described and a meaningful knowledge graph or other model can be populated with data instances to generate contextualized data. This data can be investigated and queried, with the relevant details, semantics and associated entities and concepts readily available. The AI agent can investigate the metadata and specifications, generate text-to-SQL/SPARQL/else queries, receive the structured data, query further for additional data, and ultimately present them to a user or leverage them for other actions. Moreover, the results can easily be rendered as a textual description that is understandable for LLM-based AI agents. This will manifest itself e.g. as “Record 3 of table AccntP represents a customer with the name StarZ, which is a legal entity (not a natural person) and is ranked first, making it a crucial and strategic customer. On August 2nd 2026 StarZ has placed a sales order via the Create Order process in the DOM Order Management application.”

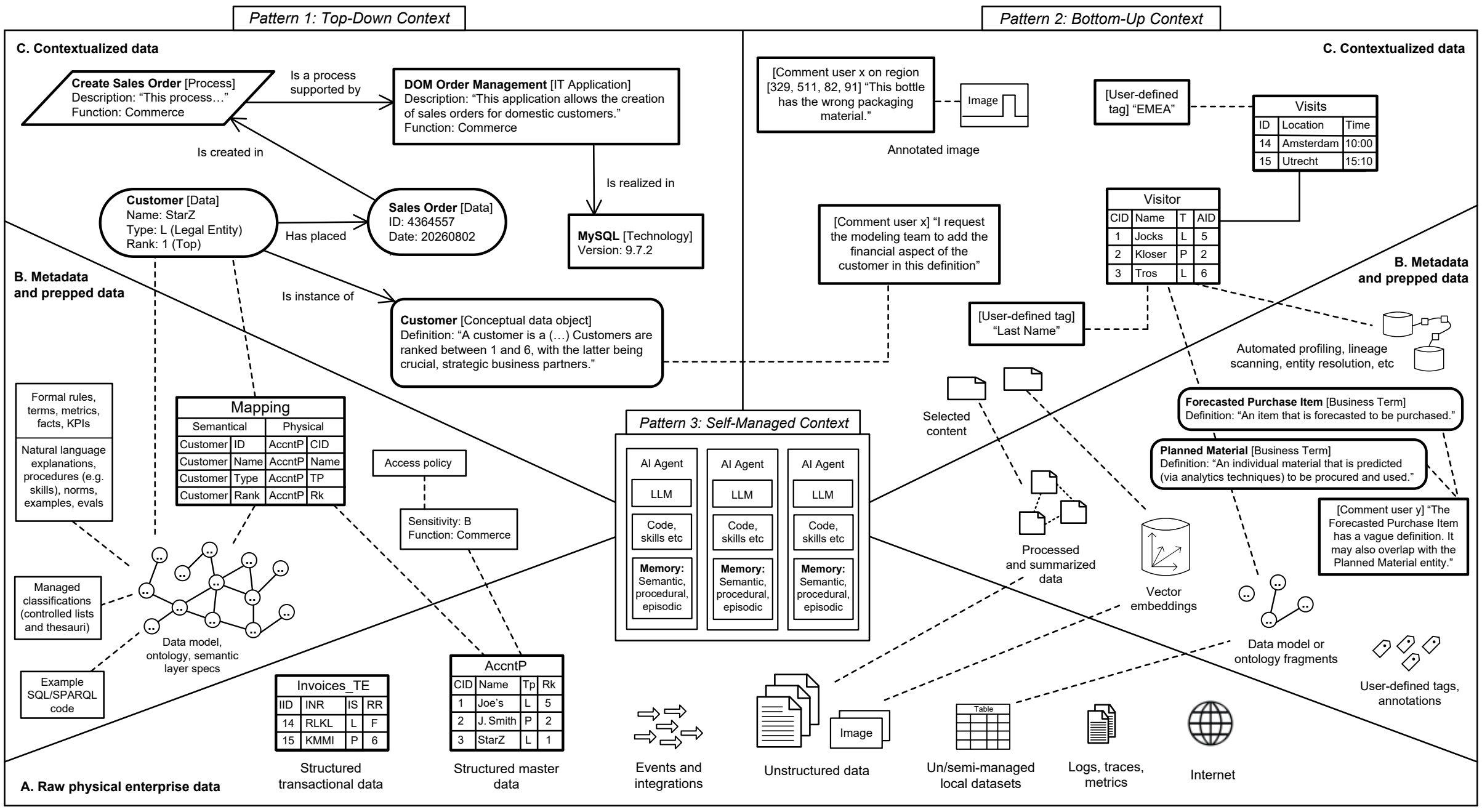

Figure 2: Illustration of the three levels of context as well as the three context management patterns. The left side shows examples that can be expected in a top-down pattern, while the right side shows typical bottom-up examples. The framework presents concepts and their interrelations; it is not an architecture or blueprint for data pipelines.

### 3.2.2 Bottom-Up Pattern

Similar to the previous section this pattern focuses on managing the metadata, documentation and background knowledge of the raw data sources that are external to the AI agents, with the aim of enabling them to work with meaningfully contextualized data. However, in the bottom-up pattern there is no enterprise authority that manages, provides or guarantees the quality and consistency of the specifications, metadata, mappings and other contextual elements. The raw data sources may therefore lack strongly managed context. What is available cannot be expected to be highly consistent with or mapped to domain- or organization-wide terminology, models and standards. The available context is based on input from direct use case stakeholders or locally automated derivations. This affords a large number and wide variety of data sources to be contextualized because the very essence of this pattern allows for a distributed and scalable setup. The right side of Figure 2 illustrates the bottom-up pattern.

The *raw data* is the same as for the top-down pattern, i.e. relevant data sources managed outside the scope of individual AI implementations. However, here it can also include data that are usually beyond the scope of an enterprise authority, such as a broad range of Internet resources.

The bottom-up pattern offers a wide variety of ways to create and generate *metadata and prepped data* for structured sources. For example, *automated profiling* results in derived textual descriptions of the datasets, proposed meaningful entity and attribute names (possibly based on the public Internet), data types, constraints, estimated sensitivity scoring and other metadata, as well as statistical insights (Abedjan et al. 2018, DAMA 2017, Azeroual et al. 2018, Shkapenyuk et al. 2025). In addition, use case stakeholders can make existing *un/semi-structured use case documentation* available. For example, explanatory wikis, tutorials, design documents, images, queries, mails, chat threads, meeting notes, transcripts, code, question-SQL pairs and other knowledge artifacts and even executables can be included in the context repository (cf. Sankar 2025, Sundell et al. 2026, Döhmen et al. 2026). Moreover, in a production setting individual human and AI users can contribute personal comments, procedures (e.g. agent skills), data quality remarks, human-AI dialogues, user preferences, seemingly successful join paths and other information to the context layer.

The bottom-up pattern also offers various ways to *describe* and *prepare* documents and other unstructured data sources. These assets can be collected in a repository and subsequently be *summarized* and *consolidated* to facilitate easier retrieval at a later stage. A separate LLM-based agent can process the information to create new and corrected summaries, articles and indexes that are maintained in natural language assets (e.g. Markdown), forming the basis for information queries at a later moment (Karpathy 2026, Anthropic 2026). Should this not sufficiently scale then meaningful indexing of texts in a large scale retrieval-augmented generation (RAG) setup for fact lookup can be supported via embeddings in vector stores (Lewis et al. 2020, Gao et al. 2024, Shan 2024). More complex reasoning over related concepts or documents can be supported by a GraphRAG approach that automatically builds up not a vector store but a graph (Han et al. 2026).

For structured data a semantically rich *data model, ontology or semantic layer* can be manually or automatically designed and built up via small bottom-up pieces (cf. Klein 2001, Sundell et al. 2026, Feilmayr & Wöß 2016). Individual use case stakeholders – e.g. project members or users of the AI implementation – may iteratively contribute explicit entities, relations, definitions and other model or ontology fragments, as well as explanatory comments, guidance, examples and test cases. Moreover, analysis tools – including LLMs – can iterate over the raw or summarized resources in order to extract entities and events, store them in a structured fashion, and add relations in order to also contribute to the model and ontology in an automated fashion (Yang & Mitchell 2016, Zhang et al. 2026).

Scanned *lineage and provenance information* as well as usage logs, data freshness and other evaluation information can detect schema and flow changes, and automatically infer what the most trustworthy, high-quality datasets are (DAMA 2017, Sundell et al. 2026, Döhmen et al. 2026).

*Classifications and vocabularies* can also be leveraged in a bottom-up fashion, although here typically take the form of *user-defined tags*. The resulting ‘folksonomies’ may therefore not be consistent with authoritative, controlled lists and may contain highly personal entries, but have nonetheless proven to be valuable for information retrieval (Kipp & Campbell 2010).

Note that the above mentioned actions are performed in a distributed fashion, by a wide variety of automated and human actors, and possibly from very local and personal viewpoints. It should thus be expected that this yields high volumes of fragmented and inconsistent context, which introduce noise and confusion for both AI agents and human users. Automated background LLM processes may therefore *summarize, organize, interrelate, make consistent or otherwise correct and consolidate* this fragmented input (Kokash et al. 2026, Karpathy 2026, Anthropic 2026). However, the effectiveness of this approach needs to be proven with more empirical evidence, as this essentially implies using LLMs in a task that is aimed at providing valid context for other LLMs, while in a data context setting these models are assumed to be untrustworthy. Scalability limitations may hamper this approach further.

Several other techniques can also be leveraged to mitigate the problems in the bottom-up pattern. First, user evaluations (e.g. up/down-voting) can be used to feed back quality signals (Bhutani 2026). However, this will not be an easy fix and may in fact even exacerbate the problem. For example, users who are unaware of the underlying data may up-vote a response because they like it (e.g. low reported costs or high sales volumes) while lacking the knowledge to assess whether it is factually correct and based on appropriate data. As a second mitigating technique the context layer may offer a mechanism to automatically derive a measure of trustworthiness of the contributor and the context, resulting in a corresponding reliability weight. For example, Databricks Genie introduced an approach similar to PageRank, taking into account the author, whether users rely on the source, how timely the content is, and whether it ties into other widely used and trusted assets (Sundell et al. 2026). However, this is vulnerable to the same limited-knowledge issue as mentioned above. Some of the assumptions will also not always hold in practice, such as that more recent data is always better.

The bottom-up and top-down management patterns can fortunately be combined to resolve remaining problems. The fragmented contextual elements yielded by the bottom-up pattern can in principle grow into accepted building blocks for larger authoritative models, ontologies and other assets (cf. Klein 2001, Feilmayr & Wöß 2016, Döhmen et al. 2026). An authority may approve, correct or merge contextual snippets that have been built up in a bottom-up fashion. The assumption is that top-down input should typically be more trustworthy than bottom-up fragments as this comes from an authoritative stakeholder that is mandated to define the truth. Section 4 discusses the combination of context management patterns in more detail.

### 3.2.3 Self-Managed Pattern

The (context of) data can also be directly managed by an individual AI agent in the form of its own non-parametric memory. This is stored external to the LLM and therefore requires meaningful context. As opposed to the top-down and bottom-up context this does not have an enterprise-wide scope, but is managed by, and typically only accessible for, the AI implementation itself. The aim is thus not to build up organization-wide general-purpose data knowledge for multiple use cases and AI agents, but to implement memory that is optimized for the specific agent and its use cases.

The *raw data* are the physical non-parametric memory stored in similar technologies as acknowledged above, in particular relational, graph and vector databases as well as text and JSON files (He et al. 2025, Long et al. 2025). It is still relevant to describe the *metadata* and related procedures to read and update the memory, although this may be embedded as code or skills in the agent implementation or harness itself. *Data prepping* in the form of summarizing, indexing and consolidating the memory is also a common theme here.

This section does not provide a detailed account of agent memory because many other publications exist on the topic. However, a brief overview and the relations with the other patterns is discussed below.

Research often distinguishes between several types of memory outside the (LLM) model (Long et al. 2025, Laird 2008, He et al. 2025, Yu et al. 2026).

- *Short-term memory*: The working memory, i.e. the agent’s state representation, for the task at hand. This forms the basis to update the agent’s long-term memory.
- *Long-term memory*: Several subtypes of updateable but relatively static memory:
  - *Semantic memory*: The information and knowledge about the world, including relationships between knowledge elements. Apart from being self-managed by the agent this can be fed from the data models, ontologies, semantic layers and explanatory texts in the generic top-down and bottom-up context, and can in the process be tailored to the given agent’s needs. Conversely, the agent’s semantic memory may also trigger the top-down and bottom-up context management patterns to make it available for other agents.
  - *Procedural memory*: The rules to perform tasks, based on feedback from previous executions. These rules can be stored as e.g. data, code or natural language (agent skills). Again, this can be self-managed but also be fed from the rules, policies and skills in the enterprise-wide context layer that is managed via the top-down and bottom-up patterns. The individual agent’s self-managed rules may also be injected into the enterprise-wide context for top-down or bottom-up handling.
  - *Episodic memory*: The agent’s concrete historical events and experiences in time and space, its so-called experiential knowledge. There is no strong relationship with generic bottom-up or top-down context because this memory is usually specific for an individual agent. However, if deemed valuable it can contribute to an enterprise-wide history store.

See the next section and Figure 3 for more on the interaction of this pattern with the other patterns.

# 4 DISCUSSION

The previous sections discussed three context management patterns, illustrated by Figure 2. The fact that these are referred to as ‘patterns’ should be taken to mean that they cannot be distinguished strictly. Many of the techniques can be found in all three patterns. For example, any pattern may use relational, vector and graph databases, as well as structured metadata, data models, ontologies and explanatory Markdown files as techniques to store information. However, the way that these assets are managed is different for each pattern, in particular regarding which actor manages context for what stakeholder. Table 1 summarizes these differences. The fact that we are dealing with patterns here also manifests itself in the observation that a single asset, such as a data model or mapping table, can be created partly top-down and partly bottom-up.

Although many techniques can be used in all patterns, it is good to note that some of them are more likely in certain patterns, and that the way that they are employed is also different. For example, in the bottom-up pattern automated data profiling can directly contribute metadata to the context layer, while in the top-down pattern the contributions (e.g. attribute names, definitions and sensitivity classifications) require a governed validation and enrichment step. Also, data models, ontologies, semantic layers and definitions will in a top-down ambition typically be as complete and consistent as possible, while a bottom-up pattern may contribute small and possibly conflicting pieces at arbitrary moments. Moreover, top-down classifications are managed by a single owner, while user-defined tags in ‘folksonomies’ are created by users or agents at the moment they classify a dataset or other asset. An important consequence of the above is that strategic decisions on data context management should not only consider what techniques are used, but also which actor manages the context via what pattern, including if, when and how validations take place.

The best approach is likely also not to employ a single pattern but to allow for multiple interacting patterns. For example, the central data management or modeling team of a large international company may develop the canonical Customer data model, including its standardized attributes, data types, definitions and entity relationships. This yields the authoritative model that the rest of the organization is required to use. A specific local project may subsequently implement an AI-driven customer ranking tool for one of the countries that the company operates in. It uses the canonical model and the central customer database. As part of this the initiative also introduces additional customer attributes for the given use case, with the data stored in the agent’s own memory (this is reflected as interaction C in Figure 3). After a successful first period the tool gets scaled up across multiple countries, and the new attributes are validated by the central modeling team (the authority) and incorporated into the canonical data model (interaction D). Alternatively, it may be decided to extend the tool to only one other country, triggering the project team to add the information regarding the new customer attributes to the company’s central metadata catalog as a local enrichment without alignment with the central team, in other words in a bottom-up fashion (interaction F). Figure 3 presents all possible interactions between patterns.

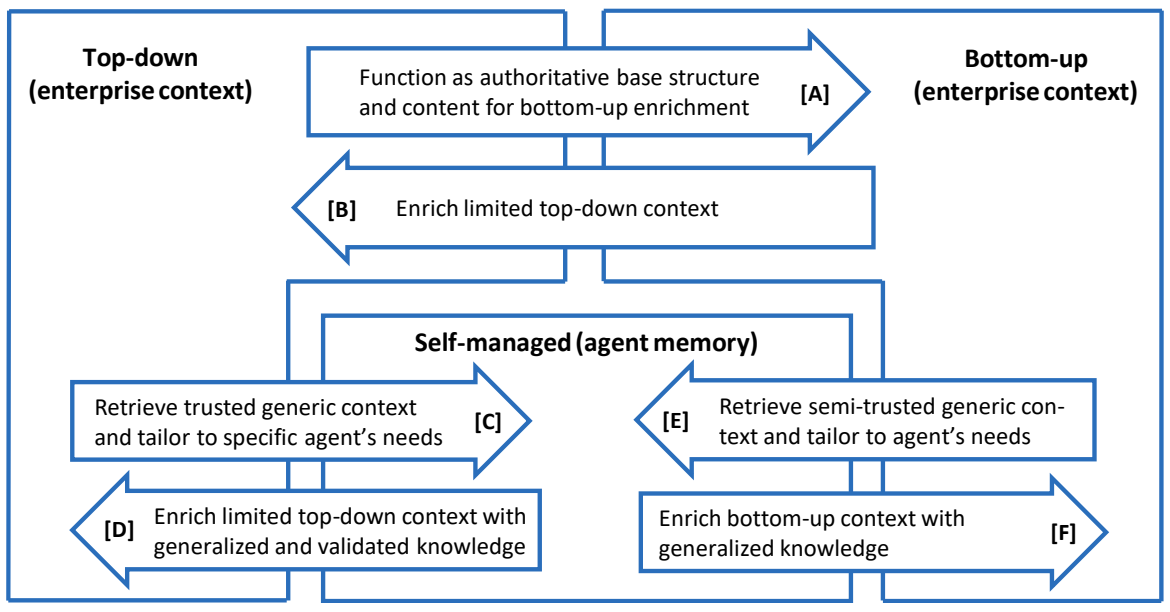

Figure 3: Interactions between context management patterns

Note that the ‘authority’ is not necessarily a central actor such as the global data management or modeling team. A temporary change initiative may also have the mandate to deliver a standardized dataset and its metadata. Consider a project that designs and creates a purchase order dataset that collects data from multiple IT applications. The team delivers the dataset, physical design, logical description of entities, attributes and definitions, example queries and agent skills to read the data. This then constitutes the authoritative enterprise context for this dataset, created with a top-down logic. Moreover, this context may be (partly) generated by automated tools or a trusted AI agent.

However, enterprise-wide context management cannot be expected to get fully automated because organizational consistency and standardization require intrinsically social processes that come with alignment, mediation and negotiation between human actors, broad acceptation as well as political awareness and even emotional sensitivity (cf. Timmermans & Epstein 2010, Ellingsen & Monteiro 2007). For now these capabilities remain in the realm of human actors. Relatedly, automation based on non-deterministic LLMs is at odds with the fact that the goal of data context is to address the limitations of this very technique. The top-down pattern in particular aims at fully accepted and trusted context, meaning some level of caution is appropriate.

To conclude, it is good to note that data context is broad and can easily grow into large volumes. At the same time the context window of AI agents is limited and comes with token consumption, so it is critical to search for and serve the appropriate selection of context to prevent excessive costs and ‘context saturation’, which endangers a coherent long-horizon understanding of data across multiple assets and interactions (Mei et al. 2025, Huang et al. 2026). Ensuring effective context scaling and filtering is thus an important task in context engineering.

# 5 CONCLUSIONS

This study puts forward a broad perspective on meaningful data context for (semi)autonomous AI. Three levels of context have been defined, namely raw data, metadata and prepped data, and contextualized data. These cover a wide variety of techniques and assets, such as highly formalized assets (e.g. data models) and natural language context. In addition, three context management patterns have been discussed – i.e. the top-down, bottom-up and self-managed patterns – as well as their interrelationships. Moreover, the context here acknowledges not only both manual and automated tasks, but also both engineering and social factors.

The results are relevant for both academia and industry. For academia a theoretical perspective on the constituents of data-related context for AI is introduced. Practitioners in industry can use this study to decide on the contextual techniques and assets to invest in. Opportunities for future research are to (further) validate the techniques, such as using enterprise architecture models to provide richer context to agents. Another relevant topic for future research is to empirically study the context management patterns and their interrelationships. Finally, novel forms of data context can be devised and experimented with.

# ACKNOWLEDGMENTS

This study has been fully conducted by a carbon-based, self-aware, emotional, living mammal. No GenAI was used to generate texts, visuals or ideas.